\documentclass[conference]{IEEEtran}
\IEEEoverridecommandlockouts
\usepackage{cite}
\usepackage{amsmath,amssymb,amsfonts}
\usepackage{algorithm}
\usepackage{algorithmic}
\usepackage{graphicx}
\usepackage{textcomp}
\usepackage{xcolor}
\usepackage{float}
\usepackage{multirow} 
\usepackage[normalem]{ulem} 
\usepackage{booktabs}  
\usepackage{afterpage}
\usepackage{bm}
\usepackage{pgfplots}
\usepackage[caption=false,font=footnotesize]{subfig}
\pgfplotsset{compat=1.18}

\def\BibTeX{{\rm B\kern-.05em{\sc i\kern-.025em b}\kern-.08em
    T\kern-.1667em\lower.7ex\hbox{E}\kern-.125emX}}
\usepackage{eso-pic}
\AddToShipoutPictureBG*{%
  \AtPageLowerLeft{%
    \put(\LenToUnit{0.5\paperwidth},\LenToUnit{0.4in}){%
      \makebox[0pt][c]{\parbox{\textwidth}{\centering\footnotesize
      This paper has been accepted for publication at IEEE INFOCOM 2027. \copyright\,2027 IEEE. Personal use of this material is permitted. Permission from IEEE must be obtained for all other uses, in any current or future media, including reprinting/republishing this material for advertising or promotional purposes, creating new collective works, for resale or redistribution to servers or lists, or reuse of any copyrighted component of this work in other works.}}}}}
\begin{document}

\title{TFPP-LLM: Temporal--Frequency Poly-Scale Patching for LLM-Based Topology-Agnostic Mobile Traffic Forecasting
}

\author{
\IEEEauthorblockN{Xintong Wang\IEEEauthorrefmark{1}, Haihan Nan\IEEEauthorrefmark{2}, and Ruidong Li\IEEEauthorrefmark{1}}
\IEEEauthorblockA{\IEEEauthorrefmark{1}\textit{Kanazawa University}, Kanazawa, Japan\\
\IEEEauthorrefmark{2}\textit{Virginia Tech}, Blacksburg, VA, USA}
}

\maketitle

\begin{abstract}
Capacity planners that do not own the underlying network, such as operators sharing base stations and virtual operators, must forecast traffic from aggregated histories, while topology, routing relationships, and base-station metadata are withheld. Under this topology-agnostic regime, a forecaster must capture multi-scale variation and periodic structure from topology-free inputs. 
Existing forecasters, however, either model temporal patterns at different resolutions or combine frequency representations without aligning local temporal--frequency structures across scales or exploiting communication-domain context. We present \textsc{TFPP-LLM}, a large language model (LLM)-based forecaster that constructs matched temporal and spectral patches at multiple sub-daily scales and integrates them through temporally queried hybrid attention with cross-branch alignment. 
Reprogramming attention maps the fused representations through vocabulary-derived latent prototypes to produce numerical tokens in the LLM embedding space. These tokens are concatenated with communication-oriented prompt tokens and processed by a frozen LLM backbone.
Across six scenarios, \textsc{TFPP-LLM} ranks first in 11 of 12 horizon-averaged mean squared error (MSE) and mean absolute error (MAE) comparisons and achieves the lowest MAE on all five targets under direct cross-scenario inference without target-scenario training. For \textit{Internet} capacity pre-allocation, it reduces shortage--wastage Cost and 95th-percentile (P95) Shortage Ratio by 17.6\% and 48.4\%, respectively, relative to Historical Mean.

\end{abstract}

\section{Introduction}
\label{sec:intro}

Mobile traffic is increasingly carried over infrastructure that the capacity planner does not own: operators serve subscribers through competitors' shared base stations~\cite{sciancalepore2017mobile,samdanis2016network}, and virtual operators lease capacity from a host~\cite{li2020mvno}. They observe only aggregated traffic, while the host's physical topology, routing relationships, and base-station metadata are withheld for commercial confidentiality~\cite{wang2024confmask}. We refer to this information-constrained setting as \emph{topology-agnostic mobile traffic forecasting}, where connectivity graphs and explicit cell configurations cannot be exploited, and future demand must be inferred primarily from historical traffic observations. Accurate forecasting matters in this setting because the forecasts directly drive capacity-planning decisions. Underestimating demand causes insufficient provisioning, capacity shortages, and quality-of-service (QoS) violations, whereas overestimating it leads to excessive provisioning and inefficient utilization of network resources.

\begin{figure}[!t]
  \centering
  \includegraphics[width=\columnwidth]{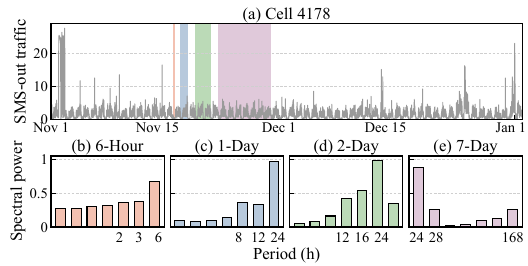}
\caption{Exploratory spectral analysis of the \textit{SMS-out} series at Milan grid cell 4178. (a) shows the two-month series. (b)--(e) show average spectral power after window-wise normalization.}
  \label{fig:tfpp_motivation}
\end{figure}

Without network context, a forecaster must rely entirely on the intrinsic characteristics of the traffic. Mobile traffic series vary across multiple time scales~\cite{wang2025dp,nan2023efficient} and exhibit periodic spectral structure induced by human mobility and service usage patterns. Fig.~\ref{fig:tfpp_motivation}(a) shows a traffic series from the Milan Call Detail Records (CDRs)~\cite{milan}, and Figs.~\ref{fig:tfpp_motivation}(b)--\ref{fig:tfpp_motivation}(e) compare spectral analyses of the same series over different window lengths. The emphasized spectral components vary with the analysis window, illustrating that traffic exhibits scale-dependent temporal--frequency structure that a single fixed-resolution representation cannot fully capture.

Existing forecasters only partially address topology-agnostic mobile traffic forecasting. Models that require explicit spatial relationships in their original formulations are not directly applicable when topology metadata is unavailable~\cite{wang2017spatiotemporal,gong2025sttf}. 
Temporal forecasters remain applicable without topology in either multivariate or channel-independent form, yet many use a single temporal resolution and leave spectral structure implicit. LLM-based forecasters can likewise operate on topology-agnostic inputs~\cite{zhou2023ofa} and provide a natural interface for combining numerical histories with textual context~\cite{jin2024time}, through which service descriptions and input-window statistics can supply communication-domain knowledge without reintroducing topology information. Nevertheless, two gaps remain. \emph{First}, existing frequency-aware LLM-based forecasters~\cite{ijcai2025p671,chowdhury2026t3time,wang2025freqllm} integrate temporal, spectral, and semantic representations, but they neither construct matched multi-scale temporal--frequency patch pairs from the same local windows nor tailor textual conditioning to topology-free communication contexts. \emph{Second}, strong end-to-end accuracy alone does not establish whether language pretraining contributes beyond the preceding representation and conditioning modules.

Motivated by these observations, we present \textsc{TFPP-LLM}. To the best of our knowledge, it is the first LLM-based topology-agnostic mobile traffic forecaster that integrates temporal, spectral, and textual representations.
\emph{Temporal--frequency poly-scale patching} (TFPP) segments each series at multiple sub-daily scales, pairing every temporal patch with its local spectrum. Since magnitude spectra omit phase-sensitive temporal information, temporal representations serve as the query during fusion. Hybrid attention with temporal queries fuses the two views, while an alignment loss encourages consistency between corresponding branch embeddings. Reprogramming attention then maps the fused tokens into the LLM embedding space through vocabulary-derived latent prototypes, and communication-oriented prompt tokens are prepended before a frozen LLM backbone. This paper makes four contributions:

\emph{(1)} \emph{Topology-agnostic problem setting and evaluation tasks.} We formalize topology-agnostic mobile traffic forecasting and evaluate it through standard forecasting, cross-scenario inference without target-scenario training, and budget-constrained capacity pre-allocation, which respectively assess within-scenario accuracy, transferability, and deployment utility.

\emph{(2)} \emph{TFPP and temporal--frequency integration.} We propose temporal--frequency poly-scale patching, which constructs matched multi-scale temporal--frequency patch pairs and preserves their shared position and scale identities through encodings. Hybrid attention uses temporal representations as queries to fuse the two views, while an alignment loss encourages consistency between corresponding branch embeddings.

\emph{(3)} \emph{Communication-oriented prompts and numerical--textual integration.} We design communication-oriented prompts for model training and cross-scenario inference. They provide communication-domain context, forecasting instruction, and input-window statistics without topology metadata. Reprogramming attention maps the fused numerical representation through the prototypes into the LLM embedding space.

\emph{(4)} \emph{Empirical evaluation.} We conduct experiments on six aggregated mobile traffic scenarios from two urban datasets in Milan and Shanghai. \textsc{TFPP-LLM} ranks first in 11 of 12 scenario-level mean squared error (MSE) and mean absolute error (MAE) metrics for standard forecasting and achieves the lowest MAE in all five target scenarios under direct cross-scenario inference. On \textit{Internet}, it reduces shortage--wastage Cost and 95th-percentile (P95) Shortage Ratio by 17.6\% and 48.4\% on average over the budget ratios, relative to Historical Mean. Ablations assess the components; controlled backbone comparisons evaluate the contribution of language pretraining.

\section{Related Work}

\subsection{Mobile and Network Traffic Forecasting}

Traffic predictors differ in their assumptions about available operator data~\cite{aouedi2025deep}. \emph{Spatio-temporal} methods exploit cross-cell or cross-grid correlations through convolutional, attention-based, or graph-based architectures that consume cross-variable observations and, in some cases, explicit spatial relationships~\cite{wang2017spatiotemporal,gong2025sttf}. Methods whose original formulations require explicit spatial relationships are not directly applicable under the topology-agnostic constraint in Sec.~\ref{sec:problem}, which excludes spatial metadata. By contrast, \emph{temporal} methods that forecast each series solely from its own history remain compatible with this constraint. Among mobile traffic methods, DP-LET~\cite{wang2025dp} performs denoising before decoupling traffic into per-channel series, while the framework in~\cite{nan2023efficient} uses seasonal decomposition and a Transformer for traffic prediction in network digital twins. These approaches improve temporal modeling of mobile traffic but do not explicitly construct local, multi-scale frequency-domain representations.

Outside the mobile domain, the broader time-series literature provides complementary tools for patch-based and frequency-aware representation learning. PatchTST~\cite{patchtst} segments time series into subseries-level patches to enhance local temporal representation, while MultiPatchFormer (\mbox{MPFormer})~\cite{multipatch} extends this idea with multi-resolution patch embeddings to improve robustness and generalizability. In frequency-aware modeling, FEDformer~\cite{zhou2022fedformer} introduces Fourier- and wavelet-enhanced blocks to capture long-range spectral structures, and TimesNet~\cite{wutimesnet} identifies dominant periods and represents sequences as 2D tensors for period-aware temporal modeling. In its original multivariate formulation, FACT~\cite{wangfact} models fine-grained variable interactions from both time and frequency views. Together, these studies provide evidence for the value of multi-resolution temporal modeling and explicit spectral information. However, none of the reviewed designs explicitly constructs matched multi-scale temporal--frequency patch pairs and regularizes consistency across corresponding branch embeddings. This gap motivates the local temporal--frequency construction in TFPP.

\subsection{LLM-Based Forecasting}

\begin{figure}[!t]
  \centering
  \includegraphics[width=\columnwidth]{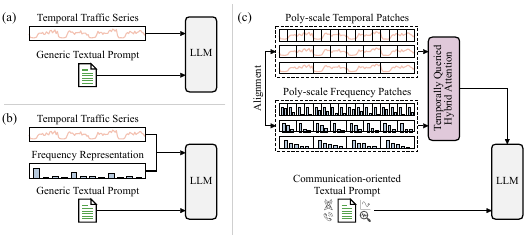}
\caption{Comparison of LLM-based forecasting methods: (a) general LLM-based forecasting methods, (b) frequency-aware LLM-based forecasting methods, and (c) the proposed \textsc{TFPP-LLM}.}
  \label{fig:pipeline_compare}
\end{figure}

LLM-based forecasters differ in whether they model frequency information explicitly. Among general approaches, One Fits All (OFA)~\cite{zhou2023ofa} uses pretrained Transformer blocks with frozen self-attention and feed-forward layers to support multiple time-series tasks. Time-LLM~\cite{jin2024time} bridges numerical time series and language models by reprogramming time-series patches with vocabulary-derived latent prototypes and using prompts as prefixes, as illustrated in Fig.~\ref{fig:pipeline_compare}(a).

More recent methods explicitly introduce frequency information, as summarized in Fig.~\ref{fig:pipeline_compare}(b). LLM-TPF~\cite{ijcai2025p671} extracts periodic features and integrates temporal, periodic, and semantic information via commonality fusion. T3Time~\cite{chowdhury2026t3time} uses horizon-aware gating to fuse temporal and spectral features, followed by adaptive multi-head cross-modal alignment with prompt embeddings. FreqLLM~\cite{wang2025freqllm} encodes global and local frequency signals and aligns them with semantic exemplars.
 
The general and frequency-aware LLM forecasters discussed above can operate without topology metadata; however, compatibility with this constraint does not by itself resolve the representation and conditioning requirements of mobile traffic. General LLM-based methods focus on adapting numerical sequences to LLMs rather than designing representations and prompts for communication traffic. The frequency-aware LLM-based forecasters do not explicitly construct matched multi-scale temporal--frequency patch pairs whose rows represent the same local windows by construction. They also do not tailor textual conditioning to communication context. \textsc{TFPP-LLM} addresses these two requirements through same-window temporal--frequency construction and communication-oriented prompting, while an alignment loss encourages consistency between corresponding branch embeddings.

\subsection{Are LLM Backbones Actually Useful?}
\label{sec:llm_useful}

The preceding representation improvements do not, by themselves, establish that an LLM backbone is necessary. Recent controlled studies report that removing the LLM, replacing it with basic attention, or randomly initializing its weights can match or improve forecasting accuracy~\cite{tan2024useful}. FreqLLM similarly reports that removing its LLM increases average MSE by only 1.85\%~\cite{wang2025freqllm}. These findings suggest that end-to-end gains may arise partly from the surrounding representation and adaptation pipeline rather than from language pretraining itself. We therefore examine this attribution question through controlled backbone comparisons, with results in Sec.~\ref{sec:evaluation}.

\section{Problem and Setting}
\label{sec:problem}

\subsection{Topology-Agnostic Forecasting}

We consider a scenario with \(C\) traffic variables, each an aggregated series of a communication service in a grid cell. Given \(\mathbf{X}=(\mathbf{X}^{(1)},\ldots,\mathbf{X}^{(C)})\in\mathbb{R}^{C\times T}\), we forecast \(\hat{\mathbf{Y}}=(\hat{\mathbf{Y}}^{(1)},\ldots,\hat{\mathbf{Y}}^{(C)})\in\mathbb{R}^{C\times M}\), with input and prediction horizons \(T\) and \(M\); the corresponding ground-truth future sequence is denoted by \(\mathbf{Y}=(\mathbf{Y}^{(1)},\ldots,\mathbf{Y}^{(C)})\in\mathbb{R}^{C\times M}\). 
We define topology-agnostic forecasting in terms of information availability: a forecaster may use causal traffic histories and topology-free textual side information \(s^{(i)}\), including domain knowledge, forecasting instructions, and input-window statistics, but it has no access to physical topology, routing relationships, spatial coordinates, base-station metadata, or externally supplied adjacency matrices or structural graphs.

\subsection{Evaluation Tasks}

\emph{1) Standard forecasting:} Forecasting performance at each prediction horizon \(M\) is measured by MSE and MAE on a chronologically held-out test set.

\emph{2) Direct cross-scenario inference:} A source-trained model is applied to target variables with \emph{unchanged weights} and no target-scenario training or fine-tuning. At inference, each method receives only the causal target histories required by its standard input formulation; prompt-based methods additionally receive topology-free side information. No target-scenario samples are ever used for training or hyperparameter selection.

\emph{3) Budget-constrained capacity pre-allocation:} At each forecast origin and for each prediction lead time, model forecasts determine how a common causal budget is divided among the scenario variables. Let $X_{i,t}$ be observed traffic at time $t$, $o$ the forecast origin, $h\in\{1,\dots,M\}$ the lead time, $Y_{i,o+h}$ the realized ground-truth target, and $A_t=\sum_i \max(X_{i,t},0)$ total demand. The budget uses weekly-seasonal history before the origin:
\begin{equation}
\mathcal{H}^{\star}_{o,h}
=
\{\tau<o \mid \mathrm{wd}(\tau)=\mathrm{wd}(o+h),\ \mathrm{tod}(\tau)=\mathrm{tod}(o+h)\},
\end{equation}
where $\mathrm{wd}(\cdot)$ and $\mathrm{tod}(\cdot)$ denote weekday and time-of-day slot; set $\mathcal{H}_{o,h}=\mathcal{H}^{\star}_{o,h}$ when nonempty and $\mathcal{H}_{o,h}=\{\tau<o\}$ otherwise. This causal history sets the common downstream budget, not model input. Given model $m$'s original-scale prediction $\hat Y^{\smash{(m)}}_{i,o,h}$ for target $Y_{i,o+h}$ and $\rho\in(0,1]$, allocate capacity using smoothed predicted-demand proportions:
\begin{equation}
c^{\smash{(m)}}_{i,o,h}
=
\rho Q_{q_{\mathrm{bud}}}\!\bigl(\{A_\tau\mid\tau\in\mathcal{H}_{o,h}\}\bigr)
\tfrac{\max(\hat Y^{\smash{(m)}}_{i,o,h},0)+\varepsilon_{\mathrm{cap}}}
{\sum\nolimits_j(\max(\hat Y^{\smash{(m)}}_{j,o,h},0)+\varepsilon_{\mathrm{cap}})},
\label{eq:capacity_allocation}
\end{equation}
where $Q_{q_{\mathrm{bud}}}(\cdot)$ denotes the $q_{\mathrm{bud}}$-quantile; $q_{\mathrm{bud}}\in(0,1)$ is the planning quantile, $\varepsilon_{\mathrm{cap}}$ is a small positive constant for numerical stability in allocation and shortage ratios, and $i,j\in\{1,\ldots,C\}$; forecasts change only the budget division. Across held-out origins and leads, performance is
\begin{equation}
\begin{gathered}
\mathrm{Shortage}^{\smash{(m)}}
=
\frac{\sum_{i,o,h}\max\!\bigl(Y_{i,o+h}-c^{\smash{(m)}}_{i,o,h},0\bigr)}
{\sum_{i,o,h}Y_{i,o+h}},\\
\mathrm{Wastage}^{\smash{(m)}}
=
\frac{\sum_{i,o,h}\max\!\bigl(c^{\smash{(m)}}_{i,o,h}-Y_{i,o+h},0\bigr)}
{\sum_{i,o,h}c^{\smash{(m)}}_{i,o,h}},\\
\mathrm{Cost}^{\smash{(m)}}
=
\lambda_u\,\mathrm{Shortage}^{\smash{(m)}}+\lambda_o\,\mathrm{Wastage}^{\smash{(m)}},
\end{gathered}
\label{eq:capacity_metrics}
\end{equation}
together with the P95 Shortage Ratio
\begin{equation}
\begin{gathered}
r^{\smash{(m)}}_{i,o,h}
=
\frac{\max\!\bigl(Y_{i,o+h}-c^{\smash{(m)}}_{i,o,h},0\bigr)}{Y_{i,o+h}+\varepsilon_{\mathrm{cap}}},\\
\mathrm{P95\ Shortage\ Ratio}^{\smash{(m)}}
=
Q_{0.95}\!\left(\{r^{\smash{(m)}}_{i,o,h}\}_{i,o,h}\right).
\end{gathered}
\label{eq:p95_shortage}
\end{equation}
Traffic and capacity quantities use original units; $\lambda_u,\lambda_o$ weight shortage and wastage, and the P95 Shortage Ratio is computed over evaluated $(i,o,h)$ instances. $\mathrm{Cost}$ captures the shortage--wastage trade-off; P95 Shortage Ratio captures tail risk.

\section{TFPP-LLM: Architecture Design}

\begin{figure*}[!t]
  \centering
  \scalebox{1}[1]{%
    \includegraphics[width=1\textwidth]{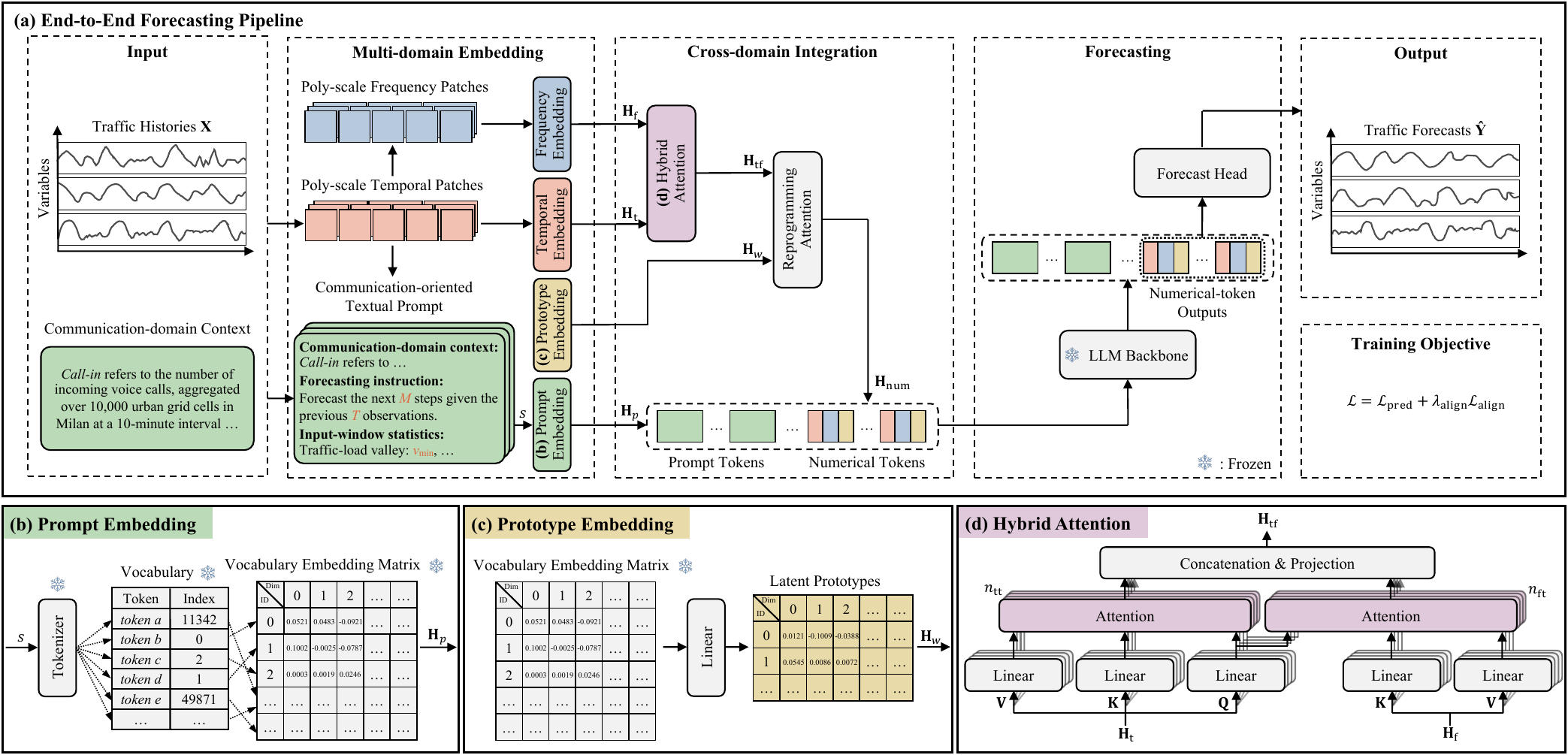}%
  }
  \caption{Overview of \textsc{TFPP-LLM}: (a) end-to-end forecasting pipeline, (b) prompt embedding, (c) prototype embedding, and (d) hybrid attention.}
  \label{fig:framework}
\end{figure*}

Fig.~\ref{fig:framework} summarizes \textsc{TFPP-LLM}. Its predictor \(f_\theta\), shared across variables, maps each variable's history \(\mathbf X^{(i)}\) and topology-free communication-oriented textual prompt \(s^{(i)}\) to \(\hat{\mathbf Y}^{(i)}\) without cross-variable mixing; the resulting forecasts are assembled into \(\hat{\mathbf Y}\).
\subsection{Multi-Domain Embedding}

For each \(\mathbf X^{(i)}\), \textsc{TFPP-LLM} applies RevIN~\cite{kim2022reversible} with its learnable affine transformation disabled, using statistics computed from the input window, yielding \(\mathbf X_{\mathrm{norm}}^{(i)}\). We construct temporal and frequency embeddings from poly-scale patching, prompt embeddings from communication-oriented textual prompts, and vocabulary-derived latent prototypes from the frozen LLM embedding matrix.

\subsubsection{Temporal Embedding}

We segment \(\mathbf{X}_{\mathrm{norm}}^{(i)}\) using the multi-scale patch-length vector
\(\mathbf{L}=(l_{1},\ldots,l_{N})\in\mathbb{N}^{N}\) and the corresponding stride vector 
\(\mathbf{R}=(r_{1},\ldots,r_{N})\in\mathbb{N}_{>0}^{N}\), where \(N\geq 1\) and \(3\leq l_n\leq T\) for \(n=1,\ldots,N\).
Here, \(N\) denotes the number of patch scales.
This design supports the representation of local traffic patterns over multiple temporal spans; in our evaluated configuration, all patch lengths correspond to sub-daily intervals.
For each scale \(n\in\{1,\ldots,N\}\), sliding windows of length \(l_n\) and stride \(r_n\) are extracted from \(\mathbf{X}_{\mathrm{norm}}^{(i)}\) after replication-padding its end by \(r_n\) steps, yielding temporal patch matrices
\(\mathbf{X}_{\mathrm{t},n}^{(i)}\in\mathbb{R}^{P_n\times l_n}\), where \(P_n=\lfloor (T-l_n)/r_n \rfloor+2\) denotes the number of patches at scale \(n\).
Let \(a_{n,p}=(p-1)r_n\) denote the zero-based start index of patch \(p\). Then \((\mathbf{X}_{\mathrm{t},n}^{(i)})_{p,u+1}=(\mathbf{X}_{\mathrm{norm}}^{(i)})_{\min(a_{n,p}+u+1,\,T)}\) for \(p=1,\ldots,P_n\) and \(u=0,\ldots,l_n-1\).

Treating the \(l_n\) within-patch samples as channels and the \(P_n\) patch indices as the Conv1D sequence axis, we compute
\begin{equation}
\mathbf{Z}^{(i)}_{\mathrm{t},n}
=
\left[
\operatorname{Conv1D}_{\mathrm{t},n}^{\,l_n\rightarrow D}
\left((\mathbf{X}_{\mathrm{t},n}^{(i)})^{\top}\right)
\right]^{\top},
\label{eq:temporal_embed}
\end{equation}
where \(\operatorname{Conv1D}_{\mathrm{t},n}^{\,l_n\rightarrow D}\) is length-preserving along the patch-index axis, \(\mathbf{Z}^{(i)}_{\mathrm{t},n}\in\mathbb{R}^{P_n\times D}\), and \(D\) is the shared numerical embedding dimension. The convolution parameters are scale-specific, and the frequency branch uses a separate set of parameters. The temporal embeddings from all scales are concatenated along the patch dimension:
\begin{equation}
\mathbf{H}_{\mathrm{t}}^{(i)}
=
\operatorname{Concat}
\left(
\mathbf{Z}^{(i)}_{\mathrm{t},1},
\ldots,
\mathbf{Z}^{(i)}_{\mathrm{t},N}
\right)
+\mathbf{E}_{\mathrm{pos}}
+\mathbf{E}_{\mathrm{scale}},
\label{eq:temporal_concat}
\end{equation}
where \(\mathbf{H}_{\mathrm{t}}^{(i)}\in\mathbb{R}^{P_{\mathrm{total}}\times D}\), \(P_{\mathrm{total}}=\sum_{n=1}^{N} P_n\). The two branches share learned position encodings indexed by \(a_{n,p}\) and learned scale encodings broadcast to all tokens at scale \(n\), forming \(\mathbf{E}_{\mathrm{pos}},\mathbf{E}_{\mathrm{scale}}\in\mathbb{R}^{P_{\mathrm{total}}\times D}\).
Within each scale, tokens follow chronological patch order; scales are concatenated in ascending \(n\), and the same order is used in both branches.

\subsubsection{Frequency Embedding}

For each \(\mathbf{X}_{\mathrm{t},n}^{(i)}\), we compute its Hann-windowed, window-gain-normalized discrete Fourier transform (DFT) magnitude:

\begin{equation}
\scalebox{1}{$\displaystyle (\mathbf{X}_{\mathrm{f},n}^{(i)})_{p,\omega}=\frac{\left|\sum_{u=0}^{l_n-1}\!\tfrac12(1-\cos\tfrac{2\pi u}{l_n-1})\!(\mathbf{X}_{\mathrm{t},n}^{(i)})_{p,u+1}\!e^{-\mathrm{j}2\pi\omega u/l_n}\right|}{\sum_{u=0}^{l_n-1}\!\tfrac12(1-\cos\tfrac{2\pi u}{l_n-1})},$}
\label{eq:fft_patch}
\end{equation}
where \(p=1,\ldots,P_n\) indexes the patch rows, \(u\) indexes the temporal samples within each patch, \(\omega \in \{0,1,\dots,\lfloor l_n/2 \rfloor\}\) indexes the retained non-redundant frequency bins, and \(\mathrm{j}\) denotes the imaginary unit.
Thus, \(\mathbf{X}_{\mathrm{f},n}^{(i)}\in\mathbb{R}^{P_n\times F_n}\), with \(F_n=\lfloor l_n/2\rfloor+1\); its rows preserve one-to-one correspondence with \(\mathbf{X}_{\mathrm{t},n}^{(i)}\) before convolution.
Using the same layout, the frequency tokens are
\begin{equation}
\mathbf{Z}^{(i)}_{\mathrm{f},n}
=
\left[
\operatorname{Conv1D}_{\mathrm{f},n}^{\,F_n\rightarrow D}
\left((\mathbf{X}_{\mathrm{f},n}^{(i)})^{\top}\right)
\right]^{\top},
\label{eq:frequency_embed}
\end{equation}
where \(\operatorname{Conv1D}_{\mathrm{f},n}^{\,F_n\rightarrow D}\) is length-preserving along the patch-index axis and \(\mathbf{Z}^{(i)}_{\mathrm{f},n}\in\mathbb{R}^{P_n\times D}\). The frequency embeddings from all scales are concatenated along the patch dimension:
\begin{equation}
\mathbf{H}_{\mathrm{f}}^{(i)}
=
\operatorname{Concat}
\left(
\mathbf{Z}^{(i)}_{\mathrm{f},1},
\ldots,
\mathbf{Z}^{(i)}_{\mathrm{f},N}
\right)
+\mathbf{E}_{\mathrm{pos}}
+\mathbf{E}_{\mathrm{scale}},
\label{eq:frequency_concat}
\end{equation}
where \(\mathbf{H}_{\mathrm{f}}^{(i)}\in\mathbb{R}^{P_{\mathrm{total}}\times D}\).

\subsubsection{Prompt Embedding}
As shown in Alg.~\ref{alg:prompt_construction} and Fig.~\ref{fig:framework}(b), we construct the textual prompt \(s^{(i)}\) for each traffic variable \(i\), with Training Prompt (TP) and Cross-Scenario Inference Prompt (CIP) modes instantiated from a shared semantic template plus input-window statistics.
Training, validation, and standard testing use TP. For direct cross-scenario inference, the same source-trained checkpoint is evaluated with either TP or CIP; CIP adds a transfer-specific instruction and guideline.

The shared semantic template provides a topology-free communication-domain context \(c_{\mathrm{CDC}}\) for each scenario and a forecasting instruction, including input horizon \(T\) and prediction horizon \(M\). The input-window statistics are computed from the normalized input window and include traffic-load valley, traffic-load peak, median traffic value, endpoint trend, and traffic periodicity lags. The endpoint trend is labeled upward, downward, or flat; the periodicity lags, measured in sampling steps, are
\begin{equation}
\mathcal{P}_{\mathrm{per}}^{(i)}=\operatorname{PeakLag}_{K,2}\!\left(\left\{\frac{\sum_{t=1}^{T-\ell}x_t^{(i)}x_{t+\ell}^{(i)}}{\sum_{t=1}^{T}(x_t^{(i)})^2+\varepsilon_{\mathrm{acf}}}\right\}_{\ell=1}^{\lfloor T/2\rfloor}\right),
\label{eq:prompt_periodicity}
\end{equation}
where \(x_t^{(i)}=X_{\mathrm{norm},t}^{(i)}\) and \(\varepsilon_{\mathrm{acf}}>0\) ensures numerical stability. \(\operatorname{PeakLag}_{K,2}\) returns up to \(K\) lag indices at positive local maxima, ordered by decreasing value and then smaller \(\ell\), after suppressing candidates within \(\pm2\) lags of an integer multiple or divisor of a higher-ranked selected lag. The valley, peak, and median summarize the normalized window's relative range and robust reference level.
\begin{algorithm}[!t]
\caption{Communication-oriented textual prompts}
\label{alg:prompt_construction}
\footnotesize
\begin{algorithmic}[1]
\REQUIRE \(\mathbf{X}_{\mathrm{norm}}^{(i)}=(X_{\mathrm{norm},1}^{(i)},\ldots,X_{\mathrm{norm},T}^{(i)})\in\mathbb{R}^{1\times T}\); prediction horizon \(M\), communication-domain context \(c_{\mathrm{CDC}}\), number of selected lags \(K\), prompt mode \(\mathsf{mode}\in\{\mathrm{TP},\mathrm{CIP}\}\).
\ENSURE Prompt \(s^{(i)}\).
\STATE Let \(\oplus\) denote string concatenation and \(\langle a:b\rangle\) a labeled prompt field.
\STATE Compute \(v_{\min}^{(i)}\), \(v_{\max}^{(i)}\), and \(v_{\mathrm{med}}^{(i)}\).
\STATE Compute \(\mathcal{P}_{\mathrm{per}}^{(i)}\) using Eq.~\eqref{eq:prompt_periodicity}.
\IF{\(X_{\mathrm{norm},T}^{(i)}-X_{\mathrm{norm},1}^{(i)}>0\)}
    \STATE \(r_{\mathrm{tr}}^{(i)}\leftarrow\) ``upward''
\ELSIF{\(X_{\mathrm{norm},T}^{(i)}-X_{\mathrm{norm},1}^{(i)}<0\)}
    \STATE \(r_{\mathrm{tr}}^{(i)}\leftarrow\) ``downward''
\ELSE
    \STATE \(r_{\mathrm{tr}}^{(i)}\leftarrow\) ``flat''
\ENDIF
\STATE \(s^{(i)}\leftarrow \texttt{<|start\_prompt|>}\)
\STATE \(s^{(i)}\leftarrow s^{(i)}\oplus\langle\text{Communication-domain context}:c_{\mathrm{CDC}}\rangle\)
\IF{\(\mathsf{mode}=\mathrm{TP}\)}
    \STATE \(g\leftarrow\) ``Forecast the next \(M\) steps given the previous \(T\) observations.''
\ELSE
    \STATE \(g\leftarrow\) ``Forecast the next \(M\) steps given the previous \(T\) observations in a direct cross-scenario inference setting by leveraging transferable patterns learned from the source scenario.''
\ENDIF
\STATE \(s^{(i)}\leftarrow s^{(i)}
\oplus\langle\text{Forecasting instruction}:g\rangle\)

\STATE \(s^{(i)}\leftarrow s^{(i)}
\oplus\text{``Input-window statistics: ''}
\oplus\langle\text{Traffic-load valley}:v_{\min}^{(i)}\rangle\)

\STATE \(s^{(i)}\leftarrow s^{(i)}
\oplus\langle\text{Traffic-load peak}:v_{\max}^{(i)}\rangle
\oplus\langle\text{Median traffic value}:v_{\mathrm{med}}^{(i)}\rangle\)

\STATE \(s^{(i)}\leftarrow s^{(i)}
\oplus\langle\text{Endpoint trend}:r_{\mathrm{tr}}^{(i)}\rangle
\oplus\langle\text{Traffic periodicity lags}:
\mathcal{P}_{\mathrm{per}}^{(i)}\rangle\)
\IF{\(\mathsf{mode}=\mathrm{CIP}\)}
    \STATE \(g_{\mathrm{CIP}}\leftarrow\) ``In direct cross-scenario inference, transfer temporal structures learned from the source scenario, focusing on endpoint trend, busy hour/daily periodicity, and recent shifts.''
    \STATE \(s^{(i)}\leftarrow s^{(i)}\oplus\langle\text{Cross-scenario inference guideline}:g_{\mathrm{CIP}}\rangle\)
\ENDIF
\STATE \(s^{(i)}\leftarrow s^{(i)}\oplus\texttt{<|end\_prompt|>}\)
\STATE \textbf{return} \(s^{(i)}\)
\end{algorithmic}
\end{algorithm}

The tokenizer maps each prompt \(s^{(i)}\) to the token-index sequence \(\bm{\tau}^{(i)}=(\tau_1^{(i)},\ldots,\tau_{L_p^{(i)}}^{(i)})\in\{0,\ldots,V-1\}^{L_p^{(i)}}\), where \(V\) is the tokenizer vocabulary size and \(L_p^{(i)}\) is the sequence length. Prompts longer than \(L_p^{\max}\) tokens are truncated, yielding \(L_p^{(i)}\leq L_p^{\max}\), with \(L_p^{\max}+P_{\mathrm{total}}\leq1024\). Looking up these indices in the frozen embedding matrix \(\mathbf{E}\in\mathbb{R}^{V\times D_{\mathrm{LLM}}}\) yields
\begin{equation}
\mathbf{H}_{p}^{(i)}
=
\mathbf{E}\!\left[\bm{\tau}^{(i)}\right],
\label{eq:prompt_embedding}
\end{equation}
where
\(\mathbf{H}_{p}^{(i)}\in\mathbb{R}^{L_p^{(i)}\times D_{\mathrm{LLM}}}\) contains the embedded prompt tokens, and
\(D_{\mathrm{LLM}}\) is the LLM embedding dimension.

\subsubsection{Prototype Embedding}

We construct vocabulary-derived latent prototypes from the frozen vocabulary embedding matrix \(\mathbf{E}\) as
\begin{equation}
\mathbf{H}_{w}
=
\mathbf{W}_{E}\mathbf{E},
\label{eq:prototype_embedding}
\end{equation}
where
\(\mathbf{W}_{E}\in\mathbb{R}^{N_w\times V}\) is a linear aggregation matrix learned jointly with the trainable model components, and
\(\mathbf{H}_{w}\in\mathbb{R}^{N_w\times D_{\mathrm{LLM}}}\) contains \(N_w\) prototypes, each a linear combination of vocabulary embeddings rather than a discrete token.

\subsection{Temporal--Frequency Integration}

Because magnitude spectra omit phase-sensitive temporal information, the hybrid attention module in Fig.~\ref{fig:framework}(d) uses temporal tokens as queries in both temporal self-attention and frequency-to-temporal cross-attention.
Let \(n_{\mathrm{head}}=n_{\mathrm{ft}}+n_{\mathrm{tt}}=D/d_h\), where \(n_{\mathrm{ft}}\) and \(n_{\mathrm{tt}}\) are the respective head counts and \(d_h\) is the head width. For branch \(b\) and attention head \(h\), define
\begin{equation}
\operatorname{Attn}_{b,h}(\mathbf Q,\mathbf K,\mathbf V)
=
\operatorname{Softmax}\!\left(
\tfrac{(\mathbf Q\mathbf W_{b,h}^{Q})(\mathbf K\mathbf W_{b,h}^{K})^{\top}}
{\sqrt{d_h}}
\right)\mathbf V\mathbf W_{b,h}^{V}.
\label{eq:attention_operator}
\end{equation}

For \(b\in\{\mathrm{ft},\mathrm{tt}\}\), with row-wise Softmax, Eq.~\eqref{eq:attention_operator} gives
\begin{equation}
\begin{aligned}
\mathbf Z_{\mathrm{ft},h}^{(i)}
&=\operatorname{Attn}_{\mathrm{ft},h}
(\mathbf H_{\mathrm{t}}^{(i)},\mathbf H_{\mathrm{f}}^{(i)},\mathbf H_{\mathrm{f}}^{(i)}),\\
\mathbf Z_{\mathrm{tt},h}^{(i)}
&=\operatorname{Attn}_{\mathrm{tt},h}
(\mathbf H_{\mathrm{t}}^{(i)},\mathbf H_{\mathrm{t}}^{(i)},\mathbf H_{\mathrm{t}}^{(i)}),
\end{aligned}
\label{eq:hybrid_heads}
\end{equation}
where \(\mathbf W_{b,h}^Q,\mathbf W_{b,h}^K,\mathbf W_{b,h}^V\in\mathbb{R}^{D\times d_h}\); the first line holds for \(h=1,\ldots,n_{\mathrm{ft}}\) and the second for \(h=1,\ldots,n_{\mathrm{tt}}\), with both outputs in \(\mathbb{R}^{P_{\mathrm{total}}\times d_h}\). The branch outputs are
\begin{equation}
\begin{gathered}
\mathbf{Z}_{\mathrm{ft}}^{(i)}
=
\operatorname{Concat}
\bigl(
\mathbf{Z}^{(i)}_{\mathrm{ft},1},\ldots,\mathbf{Z}^{(i)}_{\mathrm{ft},n_{\mathrm{ft}}}
\bigr),\\
\mathbf{Z}_{\mathrm{tt}}^{(i)}
=
\operatorname{Concat}
\bigl(
\mathbf{Z}^{(i)}_{\mathrm{tt},1},\ldots,\mathbf{Z}^{(i)}_{\mathrm{tt},n_{\mathrm{tt}}}
\bigr),
\end{gathered}
\label{eq:branch_concat}
\end{equation}
where \(\mathbf{Z}_{\mathrm{ft}}^{(i)}\in\mathbb{R}^{P_{\mathrm{total}}\times (n_{\mathrm{ft}}d_h)}\) and \(\mathbf{Z}_{\mathrm{tt}}^{(i)}\in\mathbb{R}^{P_{\mathrm{total}}\times (n_{\mathrm{tt}}d_h)}\).

The two branches are then concatenated and projected:
\begin{equation}
\mathbf{H}_{\mathrm{tf}}^{(i)}
=
\operatorname{Concat}
\left(
\mathbf{Z}_{\mathrm{tt}}^{(i)},
\mathbf{Z}_{\mathrm{ft}}^{(i)}
\right)\mathbf{W}_{\mathrm{o}},
\label{eq:hybrid_output}
\end{equation}
where \(\mathbf{W}_{\mathrm{o}}\in\mathbb{R}^{D\times D}\) and \(\mathbf{H}_{\mathrm{tf}}^{(i)}\in\mathbb{R}^{P_{\mathrm{total}}\times D}\).

\subsection{Numerical--Textual Integration}

Following Time-LLM~\cite{jin2024time}, we apply multi-head prototype-based reprogramming attention to \(\mathbf{H}_{\mathrm{tf}}^{(i)}\); prompt tokens are prepended only afterward. Let \(N_h\) denote its head count and set \(d_a=d_h\). Using Eq.~\eqref{eq:attention_operator} with \(b=\mathrm{rep}\), its \(r\)-th head is
\begin{equation}
\mathbf Z_{\mathrm{rep},r}^{(i)}
=
\operatorname{Attn}_{\mathrm{rep},r}
(\mathbf H_{\mathrm{tf}}^{(i)},\mathbf H_w,\mathbf H_w),
\label{eq:reprogram_heads}
\end{equation}
where \(r=1,\ldots,N_h\), \(\mathbf Z_{\mathrm{rep},r}^{(i)}\in\mathbb{R}^{P_{\mathrm{total}}\times d_a}\), \(\mathbf W_{\mathrm{rep},r}^{Q}\in\mathbb{R}^{D\times d_a}\), and \(\mathbf W_{\mathrm{rep},r}^{K},\mathbf W_{\mathrm{rep},r}^{V}\in\mathbb{R}^{D_{\mathrm{LLM}}\times d_a}\). Concatenating the heads and projecting to the LLM dimension gives

\begin{equation}
\mathbf{H}_{\mathrm{num}}^{(i)}
=
\operatorname{Concat}\!\bigl(
\mathbf{Z}_{\mathrm{rep},1}^{(i)},\ldots,\mathbf{Z}_{\mathrm{rep},N_h}^{(i)}
\bigr)\mathbf{W}_{\mathrm{o}}^{\prime},
\label{eq:reprogram_output}
\end{equation}
where \(\mathbf{W}_{\mathrm{o}}^{\prime}\in\mathbb{R}^{(N_h d_a)\times D_{\mathrm{LLM}}}\) and \(\mathbf{H}_{\mathrm{num}}^{(i)}\in\mathbb{R}^{P_{\mathrm{total}}\times D_{\mathrm{LLM}}}\).

The prompt tokens \(\mathbf{H}_{p}^{(i)}\) are then prepended to \(\mathbf{H}_{\mathrm{num}}^{(i)}\):
\begin{equation}
\mathbf{H}^{(i)}
=
\operatorname{Concat}
\left(
\mathbf{H}_{p}^{(i)},\mathbf{H}_{\mathrm{num}}^{(i)}
\right),
\label{eq:integrated_repr}
\end{equation}
where
\(\mathbf{H}^{(i)}
\in
\mathbb{R}^{(L_p^{(i)}+P_{\mathrm{total}})\times D_{\mathrm{LLM}}}\).
After the prompt prefix, numerical tokens remain scale-major and chronological within each scale when entering the causal LLM.

\subsection{Forecasting}

Feeding \(\mathbf{H}^{(i)}\) into the frozen LLM yields \(\mathbf{H}_{\mathrm{LLM}}^{(i)} \in \mathbb{R}^{(L_p^{(i)}+P_{\mathrm{total}})\times D_{\mathrm{LLM}}}\). Prompt padding is masked within the contextual prefix, ensuring that the final \(P_{\mathrm{total}}\) outputs correspond to numerical tokens. To reduce forecast-head parameters and mitigate overfitting, we retain their first \(D_f\) feature dimensions, with \(1\leq D_f\leq D_{\mathrm{LLM}}\), as \(\bar{\mathbf{H}}_{\mathrm{LLM}}^{(i)}\in\mathbb{R}^{P_{\mathrm{total}}\times D_f}\).

Flattening these features gives

\begin{equation}
\hat{\mathbf{Y}}_{\mathrm{norm}}^{(i)}
=
\operatorname{Flatten}\!\bigl(\bar{\mathbf{H}}_{\mathrm{LLM}}^{(i)}\bigr)\mathbf{W}_P
+\mathbf{b}_{P},
\label{eq:prediction}
\end{equation}
where
\(\hat{\mathbf{Y}}_{\mathrm{norm}}^{(i)} \in \mathbb{R}^{1\times M}\),
\(\mathbf{W}_P \in \mathbb{R}^{(P_{\mathrm{total}}D_f)\times M}\),
\(\mathbf{b}_{P}\in\mathbb{R}^{1\times M}\), and \(M\) is the prediction horizon. The target \(\mathbf{Y}_{\mathrm{norm}}^{(i)}\) is normalized with input-window RevIN statistics, which are reused to map \(\hat{\mathbf{Y}}_{\mathrm{norm}}^{(i)}\) to \(\hat{\mathbf{Y}}^{(i)}\).

\subsection{Training Objective}

The training objective is
\begin{equation}
\begin{aligned}
\mathcal{L}
&=
\mathcal{L}_{\mathrm{pred}}
+\lambda_{\mathrm{align}}\mathcal{L}_{\mathrm{align}},\\
\mathcal{L}_{\mathrm{pred}}
&=
\frac{1}{C}\sum_{i=1}^{C}
\operatorname{MAE}\!\left(
\hat{\mathbf{Y}}_{\mathrm{norm}}^{(i)},
\mathbf{Y}_{\mathrm{norm}}^{(i)}
\right),
\end{aligned}
\label{eq:total_loss}
\end{equation}
where \(\operatorname{MAE}\) averages absolute error over the \(M\) forecast steps, \(\lambda_{\mathrm{align}}\) controls alignment regularization, and \(\mathcal{L}\) is averaged over the mini-batch.

The alignment loss encourages directional consistency between branch embeddings at corresponding central patch indices without requiring identical representations. It is computed per scale on the branch embeddings \(\mathbf{Z}_{\mathrm{t},n}^{(i)}\) and \(\mathbf{Z}_{\mathrm{f},n}^{(i)}\) of Eqs.~\eqref{eq:temporal_embed} and~\eqref{eq:frequency_embed}:
\begin{equation}
\mathcal{L}_{\mathrm{align}}
=
\frac{1}{C\,P_{\mathrm{total}}}\sum_{i=1}^{C}
\sum_{n=1}^{N}\sum_{p=1}^{P_n}
\left(
1-\cos\!\left(
\mathbf{Z}_{\mathrm{t},n,p}^{(i)},\,
\mathbf{Z}_{\mathrm{f},n,p}^{(i)}
\right)
\right),
\label{eq:align_feat}
\end{equation}
where \(\mathbf{Z}_{b,n,p}^{(i)}\in\mathbb{R}^{D}\) is the neighborhood embedding centered at \(p\) in branch \(b\in\{\mathrm{t},\mathrm{f}\}\), and \(\cos(\mathbf{a},\mathbf{b})=\mathbf{a}^{\top}\mathbf{b}/(\lVert\mathbf{a}\rVert\lVert\mathbf{b}\rVert+\varepsilon_{\mathrm{align}})\) with \(\varepsilon_{\mathrm{align}}>0\) for numerical stability.

\section{Experiments}
\label{sec:evaluation}
\linespread{1.25}
\providecommand{\best}[1]{}
\renewcommand{\best}[1]{\textbf{#1}}
\providecommand{\second}[1]{}
\renewcommand{\second}[1]{\setbox0\hbox{#1}\rlap{\vrule width \wd0 height -0.8pt depth 1.2pt}\box0}
\providecommand{\scenlabel}[1]{}
\renewcommand{\scenlabel}[1]{\rotatebox[origin=c]{90}{\vrule height 7.875pt depth 3.375pt width 0pt\textit{#1}}}

\begin{table*}[!t]
  \centering
  \resizebox{\textwidth}{!}{%
  \setlength\tabcolsep{5pt}
  \renewcommand{\arraystretch}{0.85}
  \setbox\strutbox\hbox{\vrule height 0.7733\baselineskip depth 0.2267\baselineskip width 0pt}%
  \begin{tabular}{@{}c@{}|c|c|cc|cc|cc|cc|cc|cc|cc|cc|cc|cc|cc|cc|@{}}
    \cline{2-25}
    &\multicolumn{2}{c|}{\textbf{Models}}
    &\multicolumn{2}{c|}{\textbf{TFPP-LLM}}
    &\multicolumn{2}{c|}{\textbf{T3Time}}
    &\multicolumn{2}{c|}{\textbf{FreqLLM}}
    &\multicolumn{2}{c|}{\textbf{Time-LLM}}
    &\multicolumn{2}{c|}{\textbf{OFA}}
    &\multicolumn{2}{c|}{\textbf{MPFormer}}
    &\multicolumn{2}{c|}{\textbf{TimeXer}}
    &\multicolumn{2}{c|}{\textbf{iTransformer}}
    &\multicolumn{2}{c|}{\textbf{PatchTST}}
    &\multicolumn{2}{c|}{\textbf{FACT}}
    &\multicolumn{2}{c|}{\textbf{DLinear}}\\
    \cline{2-25}

    &\multicolumn{2}{c|}{\textbf{Metric}}
    &MSE&MAE&MSE&MAE&MSE&MAE&MSE&MAE&MSE&MAE&MSE&MAE
    &MSE&MAE&MSE&MAE&MSE&MAE&MSE&MAE&MSE&MAE\\
    \cline{2-25}

    &\multirow{4}{*}[-0.21pt]{\scenlabel{Internet}}
      &144
      &\best{0.243}&\best{0.332}
      &0.249&0.344
      &0.258&0.351
      &0.245&0.342
      &0.259&0.345
      &0.245&\second{0.340}
      &0.274&0.372
      &0.255&0.346
      &0.260&0.351
      &\second{0.244}&0.341
      &0.332&0.444\\
    &&288
      &\second{0.288}&\best{0.369}
      &0.300&0.384
      &\best{0.287}&0.374
      &0.292&0.381
      &0.305&0.378
      &\second{0.288}&0.377
      &0.303&0.391
      &0.292&0.377
      &\second{0.288}&\second{0.373}
      &0.299&0.385
      &0.352&0.459\\
    &&720
      &\second{0.361}&\best{0.430}
      &0.381&0.451
      &0.362&0.444
      &0.371&0.446
      &0.410&0.450
      &0.388&0.452
      &0.424&0.479
      &0.366&0.441
      &\best{0.359}&\second{0.435}
      &0.413&0.465
      &0.404&0.505\\
    &&Avg
      &\best{0.297}&\best{0.377}
      &0.310&0.393
      &\second{0.302}&0.390
      &0.303&0.390
      &0.325&0.391
      &0.307&0.390
      &0.334&0.414
      &0.304&0.388
      &\second{0.302}&\second{0.386}
      &0.319&0.397
      &0.363&0.469\\
    \cline{2-25}

    &\multirow{4}{*}[-0.21pt]{\scenlabel{SMS-in}}
      &144
      &\best{0.594}&\best{0.449}
      &0.604&\second{0.467}
      &0.616&0.470
      &0.624&0.483
      &0.636&0.475
      &0.635&0.471
      &0.619&0.469
      &0.691&0.505
      &\second{0.599}&0.475
      &0.695&0.497
      &0.635&0.516\\
    &&288
      &\best{0.636}&\best{0.499}
      &0.662&0.503
      &0.658&\second{0.501}
      &0.687&0.521
      &0.697&0.511
      &0.686&0.512
      &0.764&0.544
      &0.712&0.528
      &0.737&0.546
      &0.756&0.536
      &\second{0.655}&0.541\\
    &&720
      &\best{0.660}&\best{0.533}
      &0.735&0.558
      &0.703&\second{0.551}
      &0.764&0.573
      &0.764&0.568
      &0.763&0.575
      &0.698&\second{0.551}
      &0.778&0.580
      &0.719&0.568
      &0.882&0.625
      &\second{0.689}&0.563\\
    &&Avg
      &\best{0.630}&\best{0.494}
      &0.667&0.509
      &\second{0.659}&\second{0.507}
      &0.692&0.526
      &0.699&0.518
      &0.695&0.519
      &0.694&0.521
      &0.727&0.538
      &0.685&0.530
      &0.778&0.553
      &0.660&0.540\\
    \cline{2-25}

    &\multirow{4}{*}[-0.21pt]{\scenlabel{SMS-out}}
      &144
      &1.541&\best{0.596}
      &\best{1.512}&0.626
      &1.519&\second{0.622}
      &1.536&0.627
      &1.636&0.655
      &1.589&0.639
      &\second{1.518}&0.629
      &1.592&0.653
      &1.617&0.656
      &1.730&0.688
      &1.521&0.650\\
    &&288
      &1.548&\best{0.628}
      &\best{1.465}&0.666
      &1.510&0.645
      &1.510&\second{0.643}
      &1.690&0.698
      &1.624&0.679
      &1.602&0.697
      &1.606&0.688
      &1.702&0.698
      &1.814&0.749
      &\second{1.468}&0.662\\
    &&720
      &\second{1.582}&\best{0.642}
      &1.595&\second{0.678}
      &1.608&0.690
      &1.603&0.683
      &1.773&0.738
      &1.698&0.725
      &1.680&0.735
      &1.767&0.751
      &1.773&0.749
      &1.928&0.813
      &\best{1.576}&0.694\\
    &&Avg
      &1.557&\best{0.622}
      &\second{1.524}&0.657
      &1.546&0.652
      &1.550&\second{0.651}
      &1.700&0.697
      &1.637&0.681
      &1.600&0.687
      &1.655&0.697
      &1.697&0.701
      &1.824&0.750
      &\best{1.522}&0.669\\
    \cline{2-25}

    &\multirow{4}{*}[-0.21pt]{\scenlabel{Call-in}}
      &144
      &\best{0.242}&\best{0.303}
      &0.247&\second{0.316}
      &0.261&0.325
      &0.262&0.331
      &0.282&0.340
      &0.259&0.318
      &0.283&0.336
      &0.267&0.338
      &\second{0.246}&0.319
      &0.260&0.323
      &0.341&0.441\\
    &&288
      &\second{0.300}&\best{0.351}
      &0.353&0.388
      &0.308&0.364
      &0.325&0.379
      &0.362&0.390
      &0.345&0.382
      &0.312&\second{0.359}
      &0.321&0.378
      &\best{0.297}&0.361
      &0.312&0.366
      &0.415&0.501\\
    &&720
      &\best{0.396}&\best{0.433}
      &0.448&0.441
      &0.432&0.437
      &0.442&0.452
      &0.570&0.499
      &0.527&0.492
      &0.492&0.474
      &\second{0.401}&\second{0.435}
      &0.434&0.443
      &0.512&0.485
      &0.464&0.511\\
    &&Avg
      &\best{0.313}&\best{0.362}
      &0.349&0.382
      &0.334&0.375
      &0.343&0.387
      &0.405&0.410
      &0.377&0.397
      &0.362&0.390
      &0.330&0.384
      &\second{0.326}&\second{0.374}
      &0.361&0.391
      &0.407&0.484\\
    \cline{2-25}

    &\multirow{4}{*}[-0.21pt]{\scenlabel{Call-out}}
      &144
      &\best{0.270}&\best{0.329}
      &0.291&\second{0.337}
      &0.299&0.352
      &\second{0.284}&0.339
      &0.317&0.363
      &0.304&0.344
      &0.335&0.370
      &0.315&0.358
      &\second{0.284}&0.344
      &0.308&0.348
      &0.361&0.437\\
    &&288
      &\best{0.310}&\best{0.367}
      &0.327&0.374
      &\second{0.326}&\second{0.369}
      &0.357&0.393
      &0.402&0.381
      &0.378&0.402
      &0.363&0.392
      &0.366&0.395
      &0.344&0.383
      &0.347&0.383
      &0.426&0.491\\
    &&720
      &\best{0.401}&\second{0.432}
      &0.473&0.457
      &\best{0.401}&\best{0.425}
      &0.461&0.463
      &0.548&0.493
      &0.546&0.500
      &0.489&0.473
      &\second{0.438}&0.450
      &0.462&0.461
      &0.506&0.484
      &0.468&0.504\\
    &&Avg
      &\best{0.327}&\best{0.376}
      &0.364&0.389
      &\second{0.342}&\second{0.382}
      &0.367&0.398
      &0.422&0.412
      &0.409&0.415
      &0.396&0.412
      &0.373&0.401
      &0.363&0.396
      &0.387&0.405
      &0.418&0.477\\
    \cline{2-25}

    &\multirow{4}{*}[-0.21pt]{\scenlabel{Access}}
      &144
      &\second{0.782}&\best{0.606}
      &0.820&0.692
      &0.801&0.639
      &0.795&0.642
      &0.924&0.713
      &0.939&0.726
      &0.790&0.638
      &0.860&0.681
      &0.872&0.679
      &\best{0.764}&\second{0.633}
      &0.833&0.674\\
    &&288
      &\best{0.791}&\second{0.609}
      &0.806&\best{0.597}
      &\second{0.793}&0.638
      &0.801&0.644
      &0.796&0.646
      &0.949&0.732
      &0.797&0.641
      &0.874&0.686
      &0.878&0.681
      &0.806&0.638
      &0.839&0.675\\
    &&720
      &\best{0.793}&\best{0.610}
      &0.862&0.694
      &\second{0.801}&\second{0.643}
      &0.802&0.646
      &0.931&0.709
      &0.923&0.715
      &0.804&0.645
      &0.908&0.707
      &0.891&0.687
      &0.821&0.653
      &0.853&0.683\\
    &&Avg
      &\best{0.789}&\best{0.608}
      &0.829&0.661
      &0.798&\second{0.640}
      &0.799&0.644
      &0.884&0.689
      &0.937&0.724
      &\second{0.797}&0.641
      &0.881&0.691
      &0.880&0.682
      &\second{0.797}&0.641
      &0.842&0.677\\
    \cline{2-25}
  \end{tabular}}

  \vspace{0.5\baselineskip}
  \caption{Performance comparison of \textsc{TFPP-LLM} and baseline methods under prediction horizons \(M\in\{144,288,720\}\). Bold and underlined values denote the best and second-best results in each row.}
  \label{tab:full-shot}
\end{table*}
\linespread{1}
\afterpage{%
\begin{figure}[!t]
\centering
\includegraphics[width=\columnwidth]{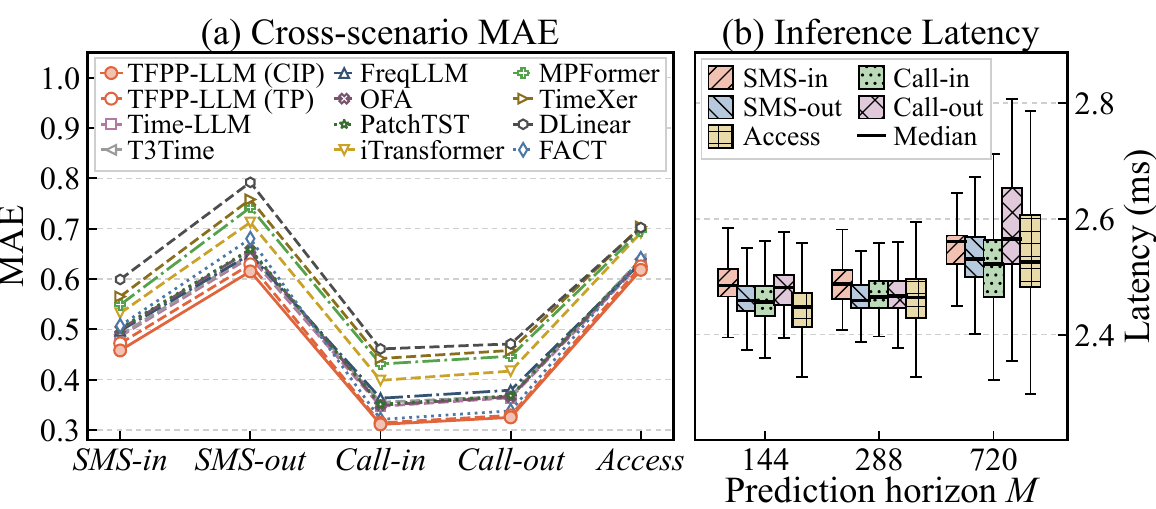}
    \caption{Direct cross-scenario inference from the Milan \textit{Internet} scenario to five unseen target scenarios. (a) MAE of all baselines and \textsc{TFPP-LLM} with CIP or TP under direct inference with \(M=144\). (b) Per-window inference latency of \textsc{TFPP-LLM} under \(M\in\{144,288,720\}\), after 10 warm-up batches.}
\label{fig:cross_service_inference}
\end{figure}%
}

\subsection{Experimental Setup}
\textit{1) Datasets:}
We evaluate \textsc{TFPP-LLM} on six real-world mobile traffic forecasting scenarios from two public datasets. The Milan CDRs~\cite{milan} provide aggregated mobile activity records over 10,000 urban grid cells from 2013-11-01 to 2014-01-01 at a 10-minute interval, from which we construct five scenarios: \textit{Internet}, \textit{SMS-in}, \textit{SMS-out}, \textit{Call-in}, and \textit{Call-out}. The Shanghai Telecom dataset~\cite{li2021profit,guo2020user,wang2019delay} contains mobile Internet access records collected from 3,233 base stations and 9,481 mobile phones. We use records from 2014-06-01 to 2014-07-31, aggregate the base-station records into a \(20\times20\) urban grid, resample them at a 10-minute interval, and construct the \textit{Access} scenario. Under the topology-agnostic constraint, topology-related metadata are excluded from model input, prompt construction, training, and evaluation. All methods otherwise retain their standard input formulations. To ensure a fair and consistent comparison across methods, we randomly sample 100 Milan grid cells for each Milan scenario and 50 Shanghai grid cells for the \textit{Access} scenario, using the same subsets across all compared methods.

\textit{2) Baselines:}
We compare \textsc{TFPP-LLM} with representative state-of-the-art forecasting models from different architectural families, including OFA~\cite{zhou2023ofa}, Time-LLM~\cite{jin2024time}, T3Time~\cite{chowdhury2026t3time}, and FreqLLM~\cite{wang2025freqllm} as LLM-based models; PatchTST~\cite{patchtst}, MPFormer~\cite{multipatch}, TimeXer~\cite{timexer}, and iTransformer~\cite{itransformer} as Transformer-based models; FACT~\cite{wangfact} as a CNN-based model; and DLinear~\cite{dlinear} as a linear-based model. 

\textit{3) Implementation Details:}
All methods used an input horizon of \(T=432\), corresponding to three days. Each traffic series was chronologically split into training, validation, and test sets at a ratio of 7:1:2. For standard forecasting, each method was trained separately for each \((\text{scenario},M)\) setting, where \(M\in\{144,288,720\}\). Direct cross-scenario inference used the corresponding checkpoints trained on \textit{Internet} with \(M=144\). The latency analysis additionally used the corresponding \textsc{TFPP-LLM} checkpoint trained separately for each \(M\in\{144,288,720\}\). Capacity pre-allocation used \(q_{\mathrm{bud}}=0.95\), \(\lambda_u=5\), \(\lambda_o=1\), and \(\rho\in\{0.8,0.9,1.0\}\).

\textsc{TFPP-LLM} used \(N=3\) patch scales with \(\mathbf{L}=(16,36,72)\) and \(\mathbf{R}=(8,18,36)\), \(D=256\), \(D_f=512\), \(n_{\mathrm{head}}=N_h=8\), \(d_a=d_h=32\), and \(N_w=1000\). Both temporal and frequency embeddings used Conv1D with kernel size 3, stride 1, and circular padding 1. The cross-attention head count \(n_{\mathrm{ft}}\) was selected based on validation performance. We set \(K=5\), \(\lambda_{\mathrm{align}}=0.05\), and \(\varepsilon_{\mathrm{cap}}=\varepsilon_{\mathrm{acf}}=\varepsilon_{\mathrm{align}}=10^{-6}\). The LLM backbone comprised the first six layers of the pretrained GPT-2 small model~\cite{radford2019language} (0.08B parameters; \(D_{\mathrm{LLM}}=768\)).

\textsc{TFPP-LLM} was trained for five epochs using the Adam optimizer with a learning rate of \(10^{-3}\) and a batch size of 108. All baselines used official implementations and validation-selected hyperparameters while retaining their standard temporal input formulations, with multivariate models using cross-variable traffic histories and channel-independent models processing each series separately. All experiments ran on two NVIDIA Quadro RTX 5000 GPUs.

\subsection{Performance Comparison}

Table~\ref{tab:full-shot} compares \textsc{TFPP-LLM} with baselines across six scenarios and prediction horizons \(M\in\{144,288,720\}\), corresponding to the next 1, 2, and 5 days. \textsc{TFPP-LLM} achieves the best horizon-averaged result in 11 of the 12 scenario--metric combinations. The only exception is the horizon-averaged MSE on \textit{SMS-out}, where it remains competitive but is slightly behind the best baseline.
Together, these results support the end-to-end competitiveness of \textsc{TFPP-LLM} against baselines from four architectural families and across Internet access, SMS, and voice-call traffic. 

Fig.~\ref{fig:cross_service_inference} illustrates direct cross-scenario inference from Milan \textit{Internet} to five unseen target scenarios. Fig.~\ref{fig:cross_service_inference}(a) compares all baselines and \textsc{TFPP-LLM} with CIP or TP under \(M=144\). The TP variant outperforms all baselines on every target, supporting the end-to-end cross-scenario transferability of the source-trained \textsc{TFPP-LLM}, without target-scenario training. CIP further lowers MAE relative to TP on every target. Because both variants share the same source-trained checkpoint and differ only in the inference-time prompt, this paired comparison supports the incremental value of CIP as transfer-specific prompt conditioning across four same-city targets and one cross-city target. 
Fig.~\ref{fig:cross_service_inference}(b) reports the per-window inference latency of the \(M\)-specific \textsc{TFPP-LLM} checkpoints across the five targets. For \(M\in\{144,288,720\}\), the target-averaged median latency is 2.46 ms, 2.47 ms, and 2.54 ms, respectively. This millisecond-scale latency supports computational feasibility under the evaluated GPU setup, while a fivefold horizon increase adds only 0.08 ms, indicating stable latency.

\begin{figure}[!t]
\centering
\includegraphics[width=\columnwidth]{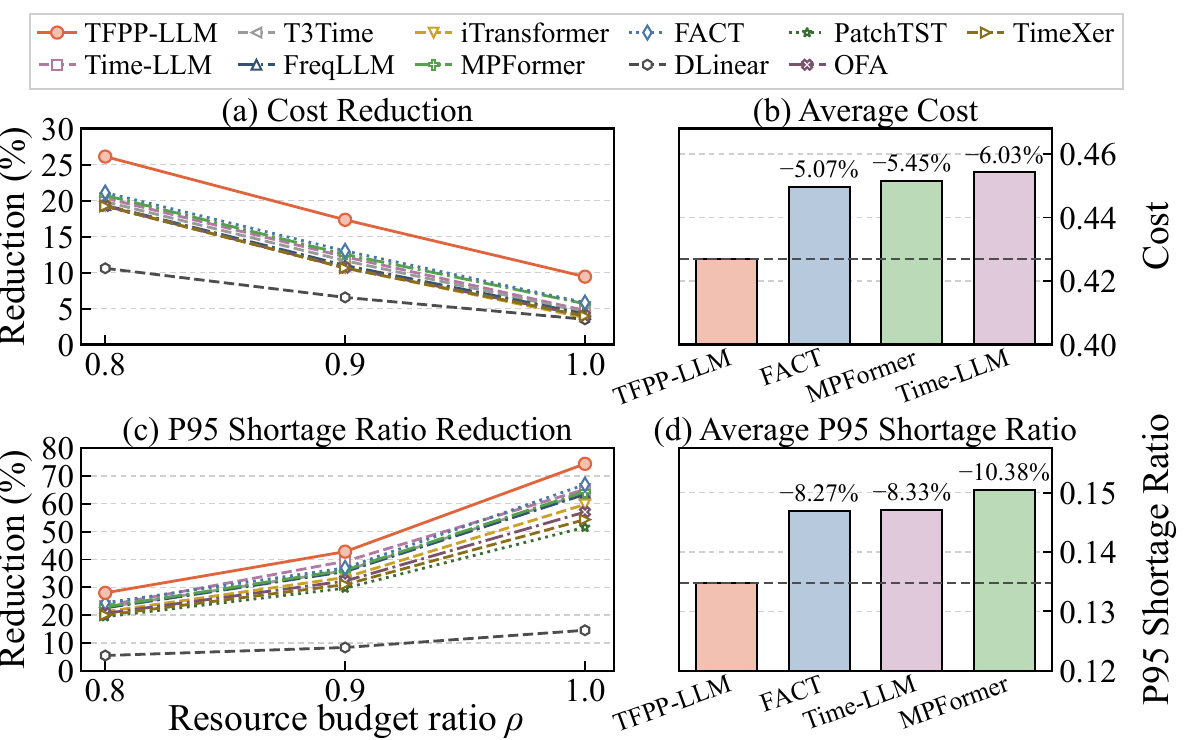}
    \caption{Budget-constrained capacity pre-allocation results on \textit{Internet} under \(M=144\). (a) and (c) show reductions in Cost and P95 Shortage Ratio over Historical Mean. (b) and (d) compare average Cost and P95 Shortage Ratio, respectively, across \(\rho\in\{0.8,0.9,1.0\}\) for \textsc{TFPP-LLM} and the methods ranked second through fourth by the corresponding metric.}
\label{fig:capacity_preallocation}
\end{figure}

Fig.~\ref{fig:capacity_preallocation} shows capacity pre-allocation on \textit{Internet} under \(M=144\). All methods share the same causal budget and allocation rule; Historical Mean supplies a causal predictor \(\hat Y^{\mathrm{hist}}_{i,o,h}=|\mathcal{H}_{o,h}|^{-1}\sum_{\tau\in\mathcal{H}_{o,h}}\max(X_{i,\tau},0)\). Relative to Historical Mean, \textsc{TFPP-LLM} achieves the largest Cost reductions of 26.1\%, 17.3\%, and 9.4\%, and P95 Shortage Ratio reductions of 28.0\%, 42.8\%, and 74.3\%, under \(\rho\in\{0.8,0.9,1.0\}\). As shown in Figs.~\ref{fig:capacity_preallocation}(b) and~\ref{fig:capacity_preallocation}(d), \textsc{TFPP-LLM} reduces the average Cost and P95 Shortage Ratio by 5.07\% and 8.27\%, respectively, relative to the second-best method. These results demonstrate that, under the evaluated offline setting, \textsc{TFPP-LLM} translates forecasting improvements into tangible allocation utility, achieving a superior shortage--wastage trade-off and lower tail-shortage risk under a fixed resource budget.

\begin{figure}[!t]
\centering
\includegraphics[width=\columnwidth]{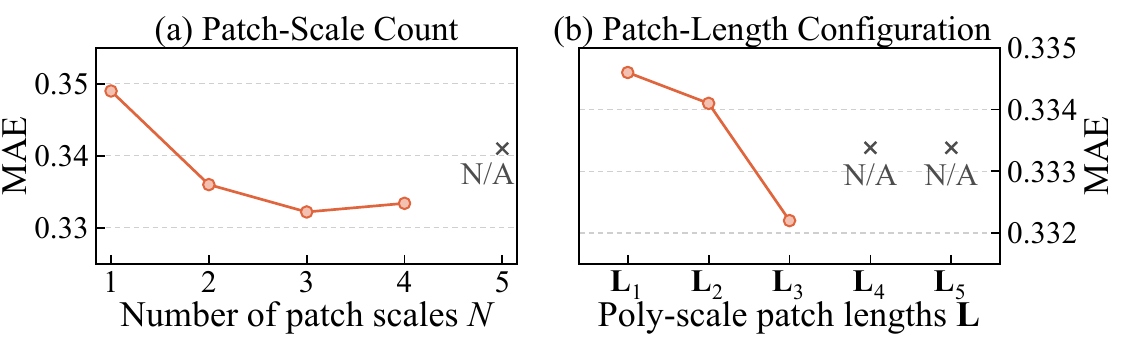}
    \caption{TFPP analysis on \textit{Internet} with \(M=144\). (a) shows MAE for one to five nested patch-length vectors: \((36)\), \((16,36)\), \((16,36,72)\), \((16,36,72,144)\), and \((8,16,36,72,144)\), respectively. (b) shows MAE for five three-scale vectors: \(\mathbf{L}_1=(16,36,144)\), \(\mathbf{L}_2=(36,72,144)\), \(\mathbf{L}_3=(16,36,72)\), \(\mathbf{L}_4=(8,16,36)\), and \(\mathbf{L}_5=(8,36,144)\). N/A indicates an out-of-memory training failure.}
\label{fig:patch_ablation}
\end{figure}

\providecommand{\best}[1]{\textbf{#1}}

\begin{table}[!t]
    \centering
    \renewcommand{\arraystretch}{0.886}
    \setbox\strutbox\hbox{\vrule height 0.8392\baselineskip depth 0.1608\baselineskip width 0pt}%
    \resizebox{1\columnwidth}{!}{
    \begin{tabular}{|l|c|c|c|c|c|cc|cc|}
        \hline
        \multicolumn{10}{|c|}{\raisebox{0.7pt}[0pt][0pt]{\textbf{(a) Module-level ablation}}} \\
        \hline
        \multirow{2}{*}[0.3pt]{\textbf{Variant}} 
        & \multirow{2}{*}[0.3pt]{\textbf{RA}} 
        & \multirow{2}{*}[0.3pt]{\textbf{FB}} 
        & \multirow{2}{*}[0.3pt]{\textbf{PP}} 
        & \multirow{2}{*}[0.3pt]{\textbf{HA}} 
        & \multirow{2}{*}[0.3pt]{\textbf{AL}} 
        & \multicolumn{2}{c|}{\textbf{\textit{Internet}}} 
        & \multicolumn{2}{c|}{\textbf{\textit{SMS-in}}} \\
        \cline{7-10}
        & & & & & 
        & MSE & MAE 
        & MSE & MAE \\
        \hline
        \textit{Proposed} & $\checkmark$ & $\checkmark$ & $\checkmark$ & $\checkmark$ & $\checkmark$ & \best{0.243} & \best{0.332} & \best{0.594} & \best{0.449} \\
        \textit{w/o RA}     &              & $\checkmark$ & $\checkmark$ & $\checkmark$ & $\checkmark$ & 0.256 & 0.341 & 0.632 & 0.463 \\
        \textit{w/o FB}     & $\checkmark$ &              & $\checkmark$ & N/A          & N/A          & 0.250 & 0.339 & 0.619 & 0.461 \\
        \textit{w/o PP}     & $\checkmark$ & $\checkmark$ &              & $\checkmark$ & $\checkmark$ & 0.261 & 0.349 & 0.611 & 0.461 \\
        \textit{w/o HA}     & $\checkmark$ & $\checkmark$ & $\checkmark$ &              & $\checkmark$ & 0.252 & 0.344 & 0.622 & 0.462 \\
        \textit{w/o AL}     & $\checkmark$ & $\checkmark$ & $\checkmark$ & $\checkmark$ &              & 0.247 & 0.342 & 0.614 & 0.460 \\
        \hline
    \end{tabular}
    }

    \vspace{1.0mm}

    \resizebox{1\columnwidth}{!}{
    \begin{tabular}{|l|c|c|c|cc|cc|}
        \hline
        \multicolumn{8}{|c|}{\raisebox{0.7pt}[0pt][0pt]{\textbf{(b) Prompt-component ablation}}} \\
        \hline
        \multirow{2}{*}[0.3pt]{\textbf{Variant}} 
        & \multirow{2}{*}[0.3pt]{\makebox[27.701pt]{\textbf{CDC}}} 
        & \multirow{2}{*}[0.3pt]{\makebox[27.701pt]{\textbf{FI}}} 
        & \multirow{2}{*}[0.3pt]{\makebox[27.701pt]{\textbf{IS}}} 
        & \multicolumn{2}{c|}{\textbf{\textit{Internet}}} 
        & \multicolumn{2}{c|}{\textbf{\textit{SMS-in}}} \\
        \cline{5-8}
        & & & 
        & MSE & MAE 
        & MSE & MAE \\
        \hline
        \textit{Proposed} & $\checkmark$ & $\checkmark$ & $\checkmark$ & \best{0.243} & \best{0.332} & \best{0.594} & \best{0.449} \\
        \rlap{\textit{w/o COP}} &              &              &              & 0.255 & 0.340 & 0.632 & 0.462 \\
        \rlap{\textit{w/o CDC}} &              & $\checkmark$ & $\checkmark$ & 0.244 & 0.333 & 0.605 & 0.455 \\
        \textit{w/o FI}     & $\checkmark$ &              & $\checkmark$ & 0.247 & 0.336 & 0.611 & 0.458 \\
        \textit{w/o IS}     & $\checkmark$ & $\checkmark$ &              & 0.246 & 0.334 & 0.630 & 0.467 \\
        \hline
    \end{tabular}
    }

    \vspace{1.0mm}

    \resizebox{1\columnwidth}{!}{
    \begin{tabular}{|l|cc|cc|}
        \hline
        \multicolumn{5}{|c|}{\raisebox{0.7pt}[0pt][0pt]{\textbf{(c) Backbone comparison}}} \\
        \hline
        \multirow{2}{*}[0.3pt]{\textbf{Variant}}
        & \multicolumn{2}{c|}{\textbf{\textit{Internet}}}
        & \multicolumn{2}{c|}{\textbf{\textit{SMS-in}}} \\
        \cline{2-5}
        & MSE & MAE
        & MSE & MAE \\
        \hline
        \makebox[149.623pt][l]{\textit{Frozen pretrained GPT-2}} & \best{0.243} & \best{0.332} & \best{0.594} & \best{0.449} \\
        \textit{Frozen randomly initialized GPT-2} & 0.258 & 0.343 & 0.618 & 0.466 \\
        \textit{Trainable Transformer (6 layers)} & 0.252 & 0.340 & 0.608 & 0.459 \\
        \textit{w/o LLM backbone} & 0.261 & 0.348 & 0.634 & 0.483 \\
        \hline
    \end{tabular}
    }

    \vspace{0.5\baselineskip}
    \caption{Ablation studies of \textsc{TFPP-LLM} on the {\normalfont\itshape Internet} and {\normalfont\itshape SMS-in} scenarios with prediction horizon \(M=144\). Bold values denote the best results in each column.}
    \label{tab:ablation}
\end{table}

\begin{figure*}[!t]
    \centering
    \includegraphics[width=\textwidth]{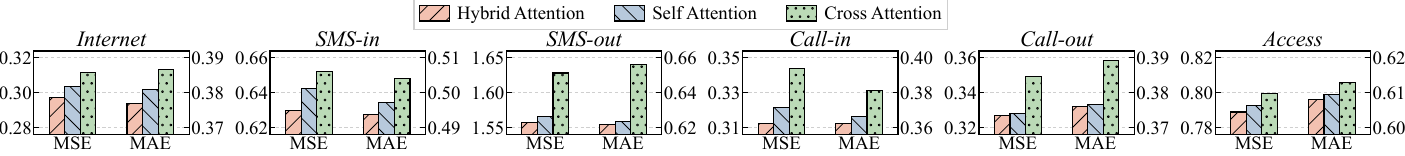}
    \caption{MSE and MAE averaged over prediction horizons \(M\in\{144,288,720\}\) for hybrid attention, pure self-attention, and pure cross-attention.}
    \label{fig:hybrid_attn_avg}
\end{figure*}

\begin{figure*}[!t]
    \centering
    \includegraphics[width=\textwidth]{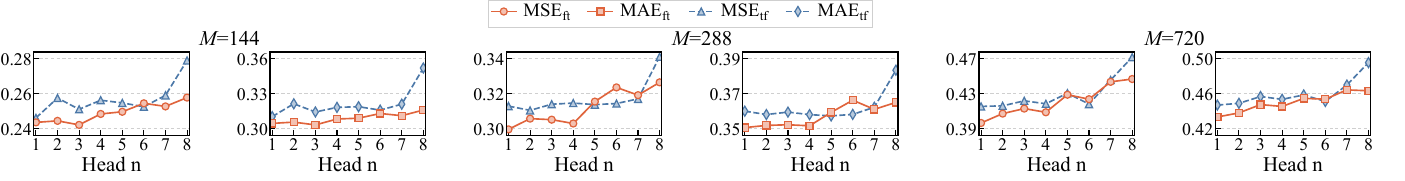}
    \caption{Comparison of frequency-to-temporal (\(\mathrm{ft}\)) and temporal-to-frequency (\(\mathrm{tf}\)) fusion under different cross-attention head settings for \textit{Call-in}.}
    \label{fig:ha_direction}
\end{figure*}

\begin{figure}[!t]
    \centering
    \includegraphics[width=\columnwidth]
    {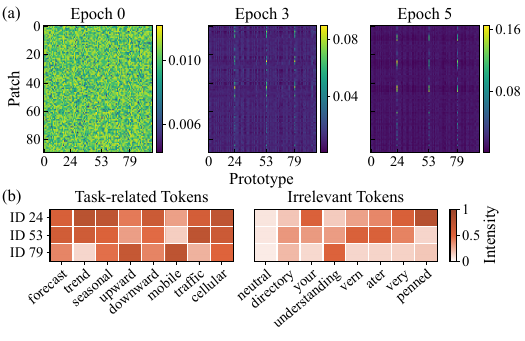}
    \caption{Visualization of reprogramming attention and
prototype--vocabulary-embedding similarity on \textit{Internet} under \(M=144\).
(a) shows the evolution of attention weights over
vocabulary-derived latent prototypes during training.
(b) shows the similarities between dominant prototypes and
embeddings of selected task-related and irrelevant
tokens, where the similarities for each prototype are min--max
normalized over the full vocabulary.}
    \label{fig:reprogram_evolution}
\end{figure}

\subsection{Model Analysis}
\textit{1) Ablation study of model design:} 
Table~\ref{tab:ablation}(a) reports module ablations on \textit{Internet} and \textit{SMS-in} under \(M=144\). The full model attains the lowest MSE and MAE in both scenarios, and every ablation raises both errors. To isolate individual design choices, \emph{w/o PP} uses a single patch length of 36; \emph{w/o FB} removes the frequency branch, making hybrid attention and alignment loss inapplicable; \emph{w/o HA} replaces hybrid attention with direct temporal--frequency concatenation followed by a linear projection; \emph{w/o AL} removes temporal--frequency alignment loss; and \emph{w/o RA} replaces prototype-based reprogramming attention with a direct linear projection into the LLM embedding space. The resulting error increases indicate the respective benefits of multi-scale local modeling, the complete spectral pathway, attention-based fusion, position-wise branch-embedding consistency, and prototype-mediated numerical--textual mapping.

Table~\ref{tab:ablation}(b) next evaluates prompt components in standard forecasting. Relative to the full model, every removal raises MSE and MAE in both scenarios. \emph{w/o COP} removes the prompt, supporting its conditioning value; \emph{w/o CDC} removes communication-domain context, supporting topology-free domain conditioning; \emph{w/o FI} removes forecasting instruction, supporting task- and horizon-aware conditioning; and \emph{w/o IS} removes input-window statistics, supporting window-specific conditioning. These results support TP and its fields as useful conditioning for standard forecasting, complementing CIP's transfer evidence in Fig.~\ref{fig:cross_service_inference}.

Table~\ref{tab:ablation}(c) replaces only the six GPT-2 layers with a six-layer Transformer trained from scratch (\emph{Trainable Transformer}) or a linear layer (\emph{w/o LLM backbone}). Relative to \emph{w/o LLM backbone}, the proposed model reduces the average MSE and MAE by 6.48\% and 6.02\%, showing that the pre-backbone pipeline alone does not attain full-model accuracy. The frozen-random control preserves GPT-2 architecture and freezing policy; its higher errors support a contribution from language pretraining. The trainable Transformer also performs worse. Thus, pretrained GPT-2 outperforms all three alternatives, addressing the concern in Sec.~\ref{sec:llm_useful}. Collectively, Table~\ref{tab:ablation}(a)--(c) supports the tested representation, fusion, alignment, conditioning, and backbone choices under the evaluated setting.

\textit{2) Analysis of TFPP:}
TFPP's scale design on \textit{Internet} is evaluated under \(M=144\), and the results are shown in Fig.~\ref{fig:patch_ablation}. Fig.~\ref{fig:patch_ablation}(a) shows that \(N=2,3,4\) yield lower MAE than the single-scale control; \(N=3\) is lowest, \(N=4\) is slightly higher, and \(N=5\) exceeds the memory limit. Fig.~\ref{fig:patch_ablation}(b) shows that \(\mathbf{L}_3=(16,36,72)\) achieves the lowest MAE among trainable configurations; settings containing length 8 exceed memory limits during training, whereas trainable settings containing length 144 yield higher MAE. Overall, the results reveal a granularity trade-off under the evaluated setup: overly fine patches incur substantially higher memory overhead, whereas overly coarse patches may obscure local traffic variations and are associated with higher MAE. The moderate configuration achieves the best balance between accuracy and trainability.

\textit{3) Analysis of hybrid attention:}
Fig.~\ref{fig:hybrid_attn_avg} compares three attention designs: hybrid attention, pure self-attention (\(n_{\mathrm{ft}}=0\)), and pure cross-attention (\(n_{\mathrm{ft}}=8\)). Hybrid attention achieves the lowest average MSE and MAE across all six scenarios. Pure self-attention models temporal dependencies without directly incorporating frequency-token values, whereas pure cross-attention omits the temporal self-attention branch and aggregates frequency-token values using temporal tokens as queries. By retaining both branches, hybrid attention effectively combines temporal self-attention with spectral fusion.

Fig.~\ref{fig:ha_direction} further compares the proposed frequency-to-temporal (temporal-query, \(\mathrm{ft}\)) direction with the reversed temporal-to-frequency (frequency-query, \(\mathrm{tf}\)) direction under different numbers of cross-attention heads on \textit{Call-in}. The temporal-query direction generally yields lower errors across the three evaluated horizons. Overall, the results indicate that effective temporal--frequency integration benefits from both branch complementarity and an appropriate query direction: spectral features are more effective as a complement to, rather than a replacement for, explicit temporal self-attention.

\subsection{A Case Study: Visualization of Reprogramming Attention}
To obtain a legible heatmap, we retrained an otherwise identical \(M=144\) model with \(N_w=100\). Fig.~\ref{fig:reprogram_evolution}(a) shows that, at epoch 0, the randomly initialized reprogramming module produces diffuse and largely unstructured attention. As training progresses,
the attention distribution becomes increasingly concentrated,
and by epoch 5, several prototypes---particularly indices 24,
53, and 79---receive prominent yet query-dependent weights
across numerical tokens. This evolution indicates that
reprogramming attention learns a selective and nonuniform use
of the shared prototype basis, rather than retaining the diffuse
mixtures observed at initialization.

Fig.~\ref{fig:reprogram_evolution}(b) shows that the displayed
prototypes have relatively high min--max-normalized cosine similarity
to embeddings of selected task-related vocabulary tokens,
including ``cellular'' and ``seasonal''. The visualization
characterizes nonuniform prototype weighting, while the higher
errors of \emph{w/o RA} in both evaluated scenarios provide evidence that this numerical--textual interface
contributes to forecasting accuracy.

\section{Conclusion}
We introduce \textsc{TFPP-LLM}, a topology-agnostic mobile traffic forecaster combining temporal--frequency poly-scale patching, communication-oriented conditioning, and progressive cross-domain integration. Across six real-world scenarios, it achieves leading performance in standard forecasting, direct cross-scenario inference, and budget-constrained capacity pre-allocation; ablations support its components and pretrained backbone. A reprogramming-attention case study reveals selective, nonuniform use of vocabulary-derived prototypes, highlighting the potential of numerical--textual interaction. This finding motivates future investigation of causally available, time-aligned public event reports and operational logs for event-aware forecasting and transfer to unseen scenarios.

\bibliography{IEEEabrv, ref}

\end{document}